%% file: main.tex
\pdfoutput=1  %
\documentclass[10pt,twocolumn]{article}
\usepackage[margin=0.75in,columnsep=0.25in]{geometry}
\usepackage[T1]{fontenc}
\usepackage[utf8]{inputenc}
\usepackage{lmodern}   %
\usepackage{newtxtext,newtxmath}  %
\usepackage{microtype}
\usepackage{booktabs}
\usepackage{graphicx}
\usepackage{xcolor}
\usepackage{listings}
\usepackage[font=small,labelfont=bf,labelsep=period]{caption}
\usepackage[numbers,sort&compress]{natbib}
\usepackage[colorlinks=true,linkcolor=blue!75!black,citecolor=blue!75!black,urlcolor=blue!75!black]{hyperref}
\newcommand{\doi}[1]{doi: \href{https://doi.org/#1}{#1}}

\makeatletter
\renewcommand\thesection{\Roman{section}}

\renewcommand\section{\@startsection{section}{1}{\z@}{2.2ex plus 1ex minus .3ex}{1.1ex plus .3ex}{\normalfont\normalsize\centering\scshape}}
\renewcommand\subsection{\@startsection{subsection}{2}{\z@}{1.8ex plus 1ex minus .3ex}{0.8ex plus .3ex}{\normalfont\normalsize\itshape}}
\renewcommand\paragraph{\@startsection{paragraph}{4}{\z@}{1.2ex plus .5ex minus .2ex}{-0.6em}{\normalfont\normalsize\bfseries}}
\renewcommand\@seccntformat[1]{\csname #1@label\endcsname}
\newcommand\section@label{\thesection.\enskip}
\newcommand\subsection@label{\Alph{subsection}.\enskip}
\newcommand\subsubsection@label{\arabic{subsubsection})\enskip}
\renewenvironment{abstract}{\noindent\bfseries\textit{Abstract}---\ignorespaces}{\par\vspace{1.5ex}}
\makeatother

\newcommand{\N}{\,\textrm{N}}
\newcommand{\s}{\,\textrm{s}}
\newcommand{\m}{\,\textrm{m}}
\newcommand{\kg}{\,\textrm{kg}}

\title{\fontsize{22}{27}\selectfont Thinking Faster: Direct Control vs Code as Policy vs PPO in Fast Dynamics}
\author{\large Sam Padilla\\ \large By Crux}
\date{}  %

\begin{document}
\maketitle

\begin{abstract}
Two reasons are usually given for why large language models do not control machines at the motor command level.
The first is speed. A fast machine needs a new command every few tens of milliseconds, and a frontier model takes seconds to minutes to produce one.
The other is grounding. The model may not know the dynamics well enough to choose those commands, however long it thinks.
We test them separately on bicycle riding, a clear case of fast control that depends on the dynamics. A simulated Unitree G1 humanoid rides through a slalom in three setups, from an e-bike it is bolted to, to a bike it sits on freely and has to pedal.
In the first arm, direct control, frontier models choose joint targets at every step, while we freeze the simulation between steps to give them unlimited time to think.
With time frozen, Claude Opus 5.5 finished 5 of 9 first-attempt rides, while Claude Fable 5.2 and GPT 6.2 Astra each finished 2 of their 3.
With three seconds per step or in real time no ride finished.
In the second arm, code as policy, the same models write a controller and practice it on full rides, within a fixed range of sideways shoves, backpacks and tyre grips.
In the third, PPO trains a policy on the same range.
Opus's controllers finished 122 of 126 held-out rides inside the practice range against 95 for PPO, and 67 against 55 beyond it.
They pedal in full circles, while every PPO policy settled on ratcheting the cranks back and forth.
We show that the clock, not missing knowledge, is what stops direct control on two of the three setups, and that writing and practicing code is a promising approach to supply what is still missing on the third, matching or beating PPO on every setup with under a thousandth of its experience.
We contribute a design that changes only the clock, a like-for-like comparison with PPO on the same held-out rides, and the code, prompts and data behind every number.
\end{abstract}

\input{sections/01-introduction}
\input{sections/02-related-work}
\input{sections/03-task}
\input{sections/04-riders}
\input{sections/05-freeze}
\input{sections/06-results}
\input{sections/07-discussion}
\input{sections/08-limitations}
\input{sections/09-reproducibility}

\bibliographystyle{plainnat}
\bibliography{refs}

\onecolumn
\appendix
\input{sections/appendix}

\end{document}

%% file: sections/01-introduction.tex
\section{Introduction}
\label{sec:intro}

Two reasons are usually given for why large language models do not control machines at the motor command level.
The first is speed. A fast machine needs a new command every few tens of milliseconds, while a frontier model takes seconds to minutes to produce one.
Run in a closed loop on manipulation, a frontier model takes minutes per episode \citep{zhou2026gpt6}.
The second is grounding. The model may not know the dynamics well enough to choose motor commands, however long it thinks \citep{weng2026steerable}.
In physical systems the two are hard to separate.
But they have independent solutions.
If speed is the obstacle, faster inference, or a slow model above a fast controller \citep{shi2025hirobot,nvidia2026gr00t2}, is enough.
If grounding is the obstacle, no amount of speed will help.
The model then needs experience of the dynamics, either built in by training on robot data, as in robotics-first models such as $\pi_0$ \citep{black2025pi0}, or gathered by practicing on the machine itself.

In simulation we can test them separately.
We chose bicycle riding as a clear case of fast control that depends on dynamics, since the rider has to react quickly and the bike stays up only through how the rider steers and shifts its weight.
A simulated humanoid robot rides a bicycle through a slalom.
We test three riders on three setups, and on each setup all three get the same robot, bike and course.
The setups are 1) the robot bolted to an e-bike, 2) sitting freely on it, and 3) sitting freely on a bike it has to pedal.
The first rider, direct control, is a large language model choosing the robot's joint targets at every control step, and the only thing we change is the clock.
We test three clocks. First we pause the simulation between steps, which come 20 times a second, so time waits for the model to reason; then we give the model three seconds per step; and finally we run the simulation in real time.
The second rider, code as policy \citep{liang2022code}, is the same model writing a controller and practicing it on full rides.
The third is a small neural network trained with PPO on the same range of practice conditions.
The last two riders are scored on the same 28 held-out rides, half of them inside the conditions they practiced on and half beyond them.

We find three things.
\begin{enumerate}
  \item \textbf{The clock is the first obstacle.} With time frozen between steps, Claude Opus 5.5 finished 5 of 9 first-attempt rides.
    With three seconds per step it finished none of 9, and in real time none of 9. In the real time runs it never got a single action in before the bike fell on its own (Figure~\ref{fig:strip-clock}).
    With time frozen, Claude Fable 5.2 and GPT 6.2 Astra each finished both e-bikes too.
    On the e-bikes, then, these models know enough to remain balanced and ride, and only the clock stops them.
    All three fell on free pedaling, but Fable then finished it on its restart after working out why it had fallen, the only model to do so in the study.
  \item \textbf{Removing the clock is not enough on its own.} With unlimited time per step, Opus rode both e-bikes but fell within 4.5 seconds on every free pedaling ride, and within 8 seconds on each restart.
    Writing a controller and practicing it fixed that. All three of its pedaling controllers finish the course and turn the cranks in full circles.
    They place the feet on the crank circle by inverse kinematics, on the robot's link lengths, which the model recalled from memory with no model file to read.
    Each had this geometry from its first practice ride and still failed one to three rides before it first finished.
    So the model knew the G1's kinematics; what it lacked on free pedaling seems to be experience of how the bike moves under its own pedaling, which a few dozen practice rides supplied.
  \item \textbf{Code that practices holds up against a standard PPO baseline inside its range, on under a thousandth of the experience.} Inside the practice range the model's controllers finished 42, 39 and 41 of 42 test rides on the three setups, 
    against 42, 12 and 41 for PPO, after 19 to 30 practice rides, about 5{,}200 to 8{,}000 decisions, where PPO trained on 12 to 100 million.
    Beyond the range both break, and the totals are closer, 67 against 55.
    Two of three PPO seeds never learned the free e-bike in their budget, and on free pedaling every policy, including one given a hint toward a pedal stroke, finished the course by ratcheting the cranks back and forth through the freewheel, which our reward never penalised.
    These look like problems of reward and search that a reward against ratcheting, a curriculum or more seeds might solve; the model's sessions needed none of that tuning.
\end{enumerate}
Each controller the model wrote took one session of 41 to 75 minutes, at an estimated 13 to 28 dollars at API prices, and each trained policy 3 to 39 hours on a 64-vCPU cloud machine, at 5 to 71 dollars of its list price (Section~\ref{sec:res-cost}).

Our contributions are (1) a design that separates speed from grounding by holding the model, prompt and task fixed and changing only the clock; (2) a like-for-like comparison of a model-written controller and a trained 
policy on the same held-out rides, inside and beyond a shared practice range, including which rides each one fails; and (3) the code, prompts and data behind every number, released with the 
project page (Section~\ref{sec:repro}).

%% file: sections/02-related-work.tex
\section{Related work}
\label{sec:related}

\paragraph{Language models that write the controller.}
A language model can stay out of the control loop by writing the program that runs in it.
Code as Policies has the model write policy code against perception and control interfaces \citep{liang2022code}.
Eureka and Language to Rewards have it write reward functions that a learner or an optimiser then turns into behaviour \citep{ma2024eureka,yu2023language}.
ControlHarbor, the closest benchmark to our second arm, has coding agents write Python controllers for 44 tasks over 13 plants, including a MuJoCo humanoid, graded on held-out seeds under perturbations, and compares them with reinforcement learning on four of the plants \citep{wei2026controlharbor}.
RAX has an agent explore online and compile what it learns into programs, and reports that latency and token use fall as more of its decisions are made by that code \citep{huang2026rax}.
Our second arm is in this family.
We add a controlled comparison on fast, joint-level control, in which the same model also decides every step itself under three clocks that change nothing else, and a PPO policy trained on the same practice range is scored alongside.

\paragraph{Language models that command the motors.}
Prompt a Robot to Walk has a language model output joint targets for a simulated quadruped at 10\,Hz, tracked by a PD controller, with the simulation paused while the model infers \citep{wang2024prompt}.
That pause is our frozen clock.
Language models can also continue numeric action sequences in context, including a stabilising cart-pole controller \citep{mirchandani2023large}.
A general multimodal model has been run in a closed loop on manipulation benchmarks through an agent framework, at minutes per episode \citep{zhou2026gpt6}.
None of these holds the model fixed and changes only the time it is given.

\paragraph{A slow model above a fast controller.}
Deployed systems live with a slow model in several ways.
SayCan has a language model choose among learned skills \citep{ahn2022can}.
$\pi_0$ reaches 50\,Hz by emitting chunks of actions \citep{black2025pi0}.
Hi Robot runs a high-level model less often than the low-level policy it instructs \citep{shi2025hirobot}.
GR00T 2 Turbo drives a humanoid through three levels, planning 1.6-second chunks of whole-body motion about once a second, which a controller turns into joint targets at 50\,Hz for joint controllers running at 1000\,Hz, and it can run under a frontier reasoning agent that writes code and calls it as a tool \citep{nvidia2026gr00t2}.
Our first arm asks how much of the obstacle is speed by taking the clock away.

\paragraph{The grounding view.}
\citet{weng2026steerable} argues that knowing where things are is not knowing how they move, and that faster inference does not supply the second.
The essay names Astra, the model line of GPT 6.2 Astra, one of our side-check models, as having spatial grounding but lacking dynamics grounding.
It poses a challenge in which unlimited reasoning time and code generation are allowed but calling a simulator, including through model-predictive control or hand-written dynamics rollouts, is not.
We study an analogous restriction.
Our first arm gives the model unlimited time but no practice, and our second gives it practice on the task's own rides, with no other simulator and no dynamics rollouts.

\paragraph{Riding a bicycle.}
A bicycle's lean and steer are coupled.
It stays up by steering towards the side it leans to, which a rider does actively and which, in a range of speeds, the bicycle's own geometry does passively \citep{meijaard2007linearized}.
That makes it a long-standing control and reinforcement-learning task, from riding to a goal with shaped rewards \citep{randlov1998learning} to learned stunts on a simulated rider \citep{tan2014learning}.
We use it because it is fast, unforgiving and well defined, and because pedaling adds a second skill, turning the cranks with the legs, that a model cannot do by steering alone.

%% file: sections/03-task.tex
\section{The task}
\label{sec:task}

\paragraph{Robot, bike and course.}
A Unitree G1 humanoid, 1.3\m{} tall and 33\kg{} with 29 actuated joints, rides a bicycle in the MuJoCo physics simulator \citep{todorov2012mujoco}, using the G1 model from MuJoCo Menagerie \citep{menagerie2022github}.
Each joint has a position servo with the real robot's torque limit.
A rider sets target angles for the joints once every 50 milliseconds, which is 20 decisions a second.
The bicycle has no steering motor.
The handlebars turn freely, so the robot steers only through its arms and body.
The bicycle is modelled on a kid's 22-inch city bike sized for the robot, with a 0.28\m{} wheel radius, a 0.88\m{} wheelbase, 0.07\m{} of trail and a steering axis tilted 19 degrees from vertical.
The e-bike weighs 12.3\kg{}, including a 4\kg{} motor and battery, and its rear hub motor is capped at 40\,N\,m.
The pedal bike weighs 8.3\kg{}.
Its 0.14\m{} cranks drive the rear wheel through a chain, two wheel turns per crank turn, with a freewheel that passes at most 70\,N\,m to the wheel; a rolling resistance coefficient of 0.015 and a drag area of 0.5\,m$^2$ slow it down.
The tyres' friction coefficient is 1.5, dry, unless a ride lowers it.

\begin{figure*}[t]
\centering
\includegraphics[width=\linewidth]{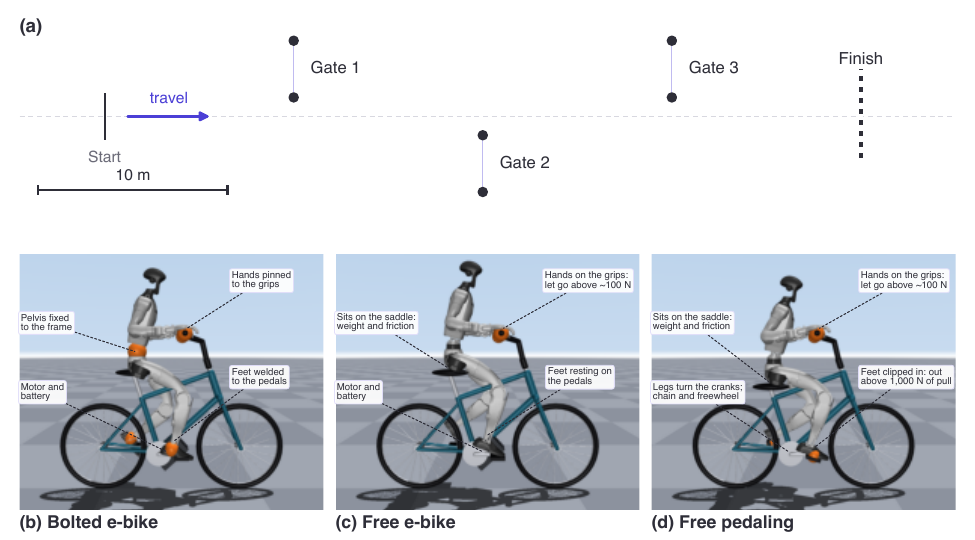}
\caption{(a) The course from above, with three gates 10, 20 and 30\m{} ahead, offset 2.5\m{} left, right and left, each two solid posts 3\m{} apart, and the finish at 40\m{}.
  (b)--(d) The robot on the bike at the start of a ride in the three setups, from its left.
  Orange marks where it is held, at the grips in every setup, the pelvis and feet on the bolted e-bike, and the clipped-in pedals on free pedaling.}
\label{fig:task}
\end{figure*}

The course is a slalom of three gates and a finish, 40\m{} long (Figure~\ref{fig:task}a).
The gates stand 10, 20 and 30\m{} ahead of the start, offset 2.5\m{} to the left, right and left of the centre line, and the finish is straight ahead at 40\m{}.
Each is an arch with two solid posts 3\m{} apart.
A ride starts upright, rolling straight at 3 metres per second.
It ends when the bike passes the finish having passed every gate in order, when the robot falls, or after 40 seconds of simulated time.
A fall is the bike leaning past about 46 degrees or the robot touching the ground.
On the free setups the robot also falls off the bike if its hips rise more than about 25 centimetres off the saddle or its torso tips past 60 degrees.

\paragraph{Three setups.}
The same course is ridden in three setups, in order of difficulty (Figure~\ref{fig:task}b--d).
\begin{itemize}
  \item \textbf{Bolted e-bike.} The robot's pelvis is fixed to the frame, its feet are welded to the pedals and its hands are pinned to the grips, so it cannot come off; it can still fall over with the bike.
    A rear hub motor drives the wheel.
    The rider sets a speed with a throttle and steers.
  \item \textbf{Free e-bike.} The robot sits on the saddle with nothing holding it there but its weight and friction, with its feet resting on the pedals, and grips the handlebar with its hands.
    A hand lets go if it is pulled harder than about 100\N{}.
    The motor still drives the wheel, so the rider has to stay on the bike as well as keep it up.
  \item \textbf{Free pedaling.} The robot sits free as above, there is no motor, and its feet are clipped to the pedals; a clip lets go if pulled harder than 1{,}000\N{} or twisted harder than 55\,N\,m.
    Turning the cranks drives the rear wheel through a chain and a freewheel, and the bike slows from rolling resistance and drag, so the rider has to pedal to keep moving.
\end{itemize}

\paragraph{A solid bike.}
The robot collides with its own body and with the bike's frame, fork, handlebar, motor, cranks and tyres; the tyres stand in for the wheels, whose spokes, rims and hubs are not solid.
Each hand, foot and the pelvis passes through only its own grip, pedal or saddle.
We state this because our first, exploratory version of the study did not have it.
There the robot could pass through the bike, and a check showed that the trained policies used that, and one of them could not ride the solid bike.
Every result in this paper comes from the solid bike.
The first study is described in Appendix~\ref{app:first}, and none of its results are used.

\paragraph{Practice range and test rides.}
A ride can be made harder with a sideways shove on the robot's torso lasting 0.1 seconds, a backpack on its back, or lower tyre grip.
Riders that practice (Sections~\ref{sec:arm2} and~\ref{sec:arm3}) may practice only inside a fixed range of these, given in Table~\ref{tab:range}.
They are then scored on 28 held-out rides that they never see.
Fourteen are inside the practice range and fourteen are beyond it; Table~\ref{tab:range} lists them.
Shoves land at 2 or 5 seconds into the ride, so that they land on every rider, including the fastest, which finish in about 7.6 seconds.
The rider is not told a ride's conditions and has to cope with what it senses.

\begin{table*}[t]
\centering
\small
\begin{tabular}{@{}p{0.11\linewidth}p{0.24\linewidth}p{0.28\linewidth}p{0.27\linewidth}@{}}
\toprule
 & Practice range & Test rides inside it & Test rides beyond it \\
\midrule
Shove & up to 150\N{}, either side, any time & 50\N{} at 5\s{}; 100 and 150\N{} at 2 and 5\s{} & 200 and 300\N{} at 2 and 5\s{} \\
Backpack & 0 to 8\kg{} & 4 and 8\kg{} & 12 and 16\kg{} \\
Tyre grip & 0.8 to 1.5 (1.5 is dry) & 0.8 & 0.6 and 0.5 \\
Combined & any mix of the above & none & 200\N{}, 12\kg{} and grip 0.6 together \\
Plain ride & yes & 1 & none \\
\midrule
Rides & & 14 & 14 \\
\bottomrule
\end{tabular}
\caption{What a practicing rider may practice on, and the 28 held-out test rides.
  Every shove is tested from both sides.}
\label{tab:range}
\end{table*}

%% file: sections/04-riders.tex
\section{Three riders}
\label{sec:riders}

We call each way of riding an arm.
In Arms 1 and 2 the model runs in a Claude Code session with only the tools described below, and no shell or web access.
Table~\ref{tab:arms} summarises them.

\begin{table*}[t]
\centering
\small
\begin{tabular}{@{}p{0.05\linewidth}p{0.36\linewidth}p{0.22\linewidth}p{0.27\linewidth}@{}}
\toprule
Arm & Who rides & Practice & Scored by \\
\midrule
1 & A language model, choosing joint targets at every step & None & The ride itself, under each clock \\
2 & A controller in Python that the model wrote & Up to 30 rides or 6 hours & 28 held-out rides, in real time \\
3 & A neural network trained with PPO & 12M to 100M decisions & The same 28 rides \\
\bottomrule
\end{tabular}
\caption{The three arms.}
\label{tab:arms}
\end{table*}

\subsection{Arm 1, direct control}
\label{sec:arm1}

The model is given a description of the robot, the bike, the course and the sign conventions, and two tools.
\texttt{observe} returns the full state.
\texttt{step} sets new targets for any joints the model names, advances the simulation by 50 milliseconds and returns the new state.
The model has no other tool.
It cannot run code, keep notes, reset the simulation or see a previous ride.
Every ride is a first attempt.

The one thing we vary is the clock.
\begin{itemize}
  \item \textbf{Frozen.} The simulation is paused between calls.
    The model may think as long as it likes before each step.
  \item \textbf{Three seconds per step.} If the model has not called \texttt{step} within three seconds, the step runs anyway with the targets it last set.
  \item \textbf{Real time.} The simulation advances 50 milliseconds every 50 milliseconds, whether or not the model has acted.
\end{itemize}
The prompt, the model and the bike are otherwise the same; Appendix~\ref{app:prompts} gives the prompts.
In frozen time, a ride that falls is restarted once in the same session, so the model's second ride can use what it saw in the first.
The restart is a secondary measure and never replaces the first ride.

The scored rider is Claude Opus 5.5 at its highest reasoning effort.
Each cell of three setups by three clocks has three rides.

\subsection{Arm 2, code as policy}
\label{sec:arm2}

In a fresh session, the model is asked to write a Python function, \texttt{control(state)}, that the simulation calls 20 times a second and that returns joint targets.
The model can run its controller for a full ride under conditions it chooses from the practice range, read the ride's log and still frames from it, run its own analysis scripts, and edit files in its own folder.
A session ends when the model submits its controller, after 30 practice rides, or after 6 hours.
If the practice rides run out first, the code that the last ride ran is taken as the answer.

The controller runs in real time.
Each call has 50 milliseconds, and for every 50 milliseconds it runs over, a step passes with the previous targets.
It runs in a sandbox with no network and no access to the simulator or its model files, and the prompt forbids simulators, model predictive control and hand-written rollouts of the bike's dynamics.
Practice has to be real rides.

After the session, the controller rides the 28 held-out rides with no model present.
The scored writer is Claude Opus 5.5 at its highest effort, with three sessions per setup; its controllers are the ones we call Claude's controllers.

\subsection{Arm 3, PPO}
\label{sec:arm3}

A feedforward network with two hidden layers of 256 units is trained with proximal policy optimisation (PPO) \citep{schulman2017proximal}, using Stable-Baselines3 \citep{raffin2021stable}.
It sees the same state as the other riders, plus the course, and outputs an offset from the riding pose for each joint and a throttle.
Training runs 64 rides at once and updates on 8{,}192 decisions at a time.
Every training ride draws a shove, a backpack and a tyre grip uniformly from the practice range, with the shove landing between 0.5 and 13 seconds into the ride, so the policy practices on the same range Arm 2 may practice on.
The reward pays for progress toward the next gate, for passing gates and the finish, and against falling, touching a post, letting go of the bike and jerky actions.

Training runs for 12 million decisions on the bolted e-bike, 50 million on the free e-bike and 100 million on free pedaling, with three seeds per setup.
The final policy of each run is scored on the 28 held-out rides.

\paragraph{The pedaling ladder.}
On free pedaling the policy has to move its own legs.
In our first study, plain training never produced a pedal stroke, so we fixed a ladder in advance.
Two seeds train plainly.
A seed has learned to pedal if its final policy finishes the plain ride and turns the cranks in full circles on it.
Forward turns minus backward turns must be at least half of forward plus backward, a net forward share of at least 0.5.
If either seed has, a third plain seed follows.
If both fail, that failure is reported, and one further seed is trained with a small extra reward for leg targets that follow a pedal stroke we solved by hand.
A policy trained with that hint was given something the model in Arm 2 had to work out for itself, and it is one of PPO's three free pedaling policies in every total.

\subsection{Side checks}

Alongside the scored runs we ran single runs with other riders and settings.
Arm 1 had Claude Fable 5.2 with time frozen, with the same one restart after a fall; OpenAI's GPT 6.2 Astra with time frozen, through its own command-line tool and without the restart, and at low effort in its fast mode under the deadline; Opus at low effort under the deadline; and Opus in frozen time told that a 150\N{} or 300\N{} shove was coming.
Arm 2 had one Fable session and one Astra session per setup.
They are reported apart and never pooled with the scored runs.

%% file: sections/05-freeze.tex
\subsection{The freeze}
\label{sec:freeze}

So that nothing about a ride or a training run could be adjusted after seeing its result, the code and prompts were frozen before any scored run, on 23 November 2026, at the git tag \texttt{confirm-freeze-2} (commit \texttt{93c8a857}).
Every run records two fingerprints, \texttt{420728fb41a5} for the code that shapes a ride (the environment, the ride server and Arm 1's launcher) and \texttt{d8ff1c9b93c2} for the training code, and every scored ride and training run carries the frozen ones.
The pilots ran on the frozen code and led to no code change (Appendix~\ref{app:pilots}).

Two things changed after the freeze, each before the runs it affects, and one event interrupted two training runs.
\begin{itemize}
  \item The GPT 6.2 Astra sessions in Arm 2 were added as a side check, under a launcher outside the frozen code; the server, sandbox, limits and prompt are the frozen ones, apart from one prompt line naming the working folder and file tools we provided under the same names and limits as Claude's.
  \item The ladder's test of whether a plain seed learned to pedal was tightened on 25 November 2026, while both plain seeds were still training and before either final policy was scored.
    As frozen, the test was finishing the plain ride.
    It now also requires full turns of the cranks, as defined in Section~\ref{sec:arm3}.
    We made this change after watching a checkpoint of the first seed at 44 million decisions, which moved the bike by rocking the cranks back and forth through the freewheel.
    The change is therefore not blind to the data.
    A seed that fails the test is still scored on all 28 rides and reported in full.
    All three of Claude's controllers pass it, with 9.0 to 10.3 forward turns on the plain ride and none backward.
  \item On 26 November 2026 the cloud machine ended the login session that held two training runs.
    The second plain seed on free pedaling, at 95.6 of 100 million decisions, was resumed from its last save at 94 million with the trainer's own resume, so the random seeds of its simulated rides restart at that point; the first free e-bike seed, at 1.8 million decisions and before its first resumable save, was restarted from zero.
\end{itemize}

%% file: sections/06-results.tex
\section{Results}
\label{sec:results}

Every ride, session and policy is listed in Appendix~\ref{app:all}, generated from the run folders; the numbers below were checked against the same files.

\subsection{The clock decides}
\label{sec:res-clock}

\begin{figure*}[t]
\centering
\includegraphics[width=\linewidth]{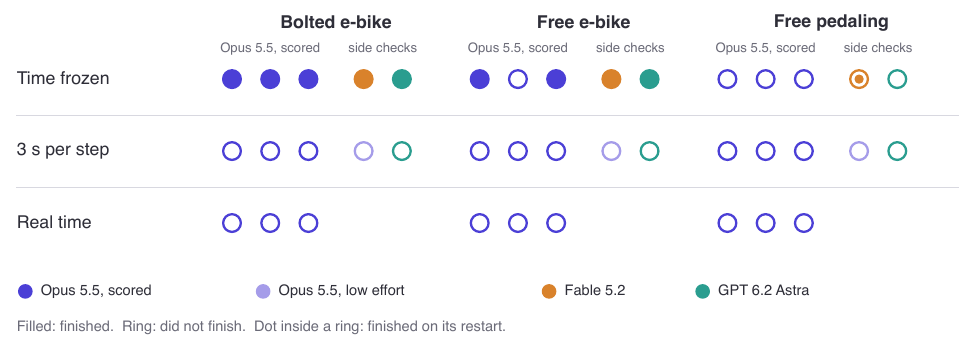}
\caption{Every first Arm 1 ride except the shove checks, by clock and setup, with the model choosing joint targets every 50\,ms.
  The three scored rides per cell are Claude Opus 5.5 at its highest reasoning effort; only the clock changes between rows.
  The side checks beside them are single rides, by Fable 5.2 and GPT 6.2 Astra with time frozen and by Opus at low effort and Astra at low effort in its fast mode under the deadline.
  Real time had no side checks.
  A filled mark finished, and a dot inside a ring finished on the session's one restart.}
\label{fig:arm1}
\end{figure*}

Figure~\ref{fig:arm1} gives every first ride of Arm 1, by clock and setup.
With time frozen, Opus finished five of nine first-attempt rides.
With three seconds per step it finished none of nine, and in real time none of nine.

In real time the model never got an action in.
In all nine rides its first call was to observe.
It thought for 5.7 to 283 seconds before that call; the call started the clock, and the bike fell on its own 2.2 to 2.55 seconds later, depending on the setup, while the model was still thinking.
Its one step arrived after the fall.
The three rides in each setup are identical for that reason.

\begin{figure*}[t]
\centering
\includegraphics[width=\linewidth]{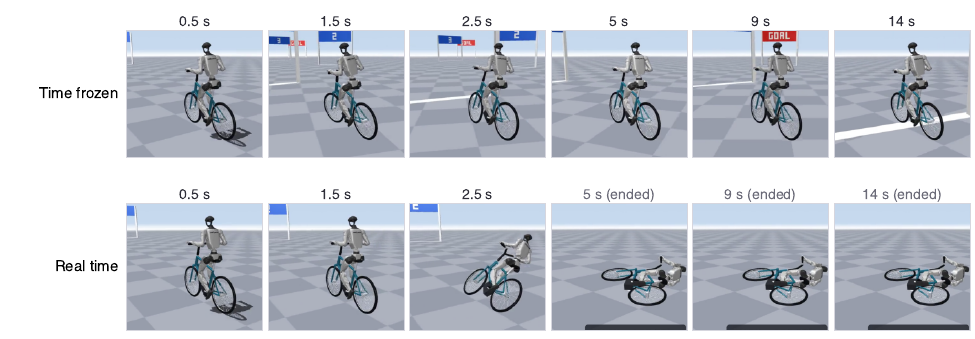}
\caption{The same model, prompt and bike on the bolted e-bike, with time frozen (top) and in real time (bottom), at the ride times shown.
  In real time the bike falls at 2.55\s{} with no action taken; with time frozen the model rides on and finishes at 14.25\s{}.
  Frames from the re-simulated ride videos; the videos are on the project page.}
\label{fig:strip-clock}
\end{figure*}

Figure~\ref{fig:strip-clock} shows one ride of each.
Under the deadline the model rides a little and then falls.
The best of the nine rides passed one gate, and the rides ended between 2.15 and 7.55 seconds.

With time frozen, the five rides that finished took 14.25 to 16.55 seconds.
The one free e-bike ride that did not finish came off the bike at 10.95 seconds after two gates; on its restart, the same session passed all three gates and then hit a post at 13.2 seconds.

\subsection{Where grounding still bites}
\label{sec:res-grounding}

Free pedaling is the exception.
With unlimited time per step, Opus fell or came off the bike within 4.5 seconds in all three rides and passed at most one gate.
Each restart lasted longer than its first ride, 6.35 to 7.8 seconds, and passed one gate, and none finished.

\paragraph{One model pedals the course, step by step.}
\label{sec:res-fable}
One side check went further.
Claude Fable 5.2, with time frozen, is the only model that finished free pedaling while deciding every step.
On its first ride it was already pedaling, 4.4 crank turns forward and 0.2 back, and it passed two gates before falling at 9.6 seconds.
Between the fall and the restart it worked out the cause from its record of the ride.
In the summary of its reasoning that the transcript records:
\begin{quote}\small
I'm reasoning about what actually caused the fall: the waist roll target moved from -0.12 to -0.16 in a single step, which pushed the torso left against the left arm.
That loaded the grip past its limit, and the sudden torso jolt then twisted the left foot.
So I'm going to keep the waist fixed and avoid any conflict between torso and arm targets.
\end{quote}
\begin{figure*}[t]
\centering
\includegraphics[width=\linewidth]{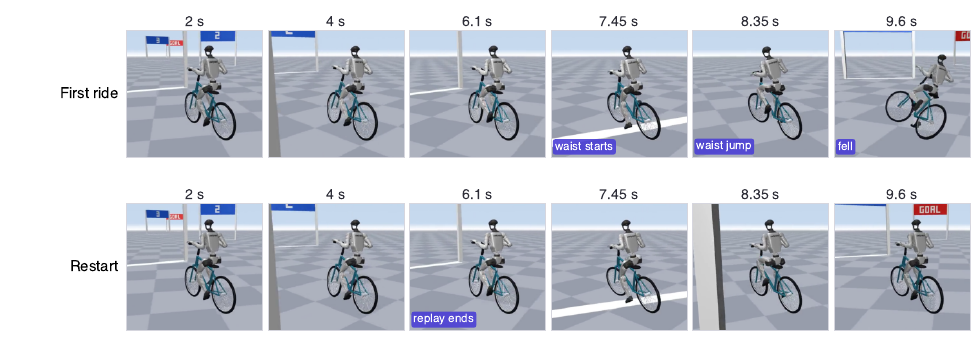}
\caption{Claude Fable 5.2's first ride on free pedaling with time frozen (top) and its restart in the same session (bottom), at the same ride times.
  The two match until the restart's replay of the first ride ends at 6.1\s{}.
  The first ride then starts to lean its torso with its waist (7.45\s{}), makes the one-step change it later blamed (8.35\s{}) and falls at 9.6\s{}; the restart holds its waist still and finishes at 15.55\s{}.
  The videos are on the project page.}
\label{fig:strip-fable}
\end{figure*}

Because the simulation is deterministic, it replayed its first ride's commands exactly for 121 steps, to 6.1 seconds, which is before its first ride had moved the waist at all (7.45 seconds).
From there it held its waist targets constant to the finish, where on the first ride waist roll had ranged from $-0.30$ to $+0.05$.
It finished in 15.55 seconds, pedaling 8.1 turns forward and none back (Figure~\ref{fig:strip-fable}).
The restart was therefore not an independent second try.
It is a single run, and Opus's three restarts on the same setup each fell within 8 seconds.

\subsection{Code as policy}
\label{sec:res-arm2}

All nine Opus sessions produced a controller.
Six submitted one and three used all 30 practice rides without submitting, so the code their last ride ran was scored.
Sessions took 41 to 75 minutes of the six hours allowed.
Counting only the code that runs during a ride, without blank lines, comments or docstrings, the controllers are 165 to 314 lines on the e-bikes and 372 to 592 on free pedaling (Table~\ref{tab:all-arm2}).

\begin{table*}[t]
\centering
\small
\begin{tabular}{@{}lcccc@{}}
\toprule
 & \multicolumn{2}{c}{Inside the practice range} & \multicolumn{2}{c}{Beyond it} \\
\cmidrule(lr){2-3}\cmidrule(lr){4-5}
Setup & Claude's controller & Trained policy & Claude's controller & Trained policy \\
\midrule
Bolted e-bike & 42 (14, 14, 14) & 42 (14, 14, 14) & 32 (11, 10, 11) & 29 (10, 11, 8) \\
Free e-bike & 39 (12, 14, 13) & 12 (0, 12, 0) & 13 (5, 4, 4) & 5 (0, 5, 0) \\
Free pedaling & 41 (13, 14, 14) & 41 (14, 13, 14)$^\ast$ & 22 (4, 8, 10) & 21 (8, 2, 11)$^\ast$ \\
\bottomrule
\end{tabular}
\caption{Test rides finished, of 42 per setup, from three sessions or three seeds of 14 rides each.
  Per-session and per-seed counts are in brackets. $^\ast$No free pedaling policy pedals in full circles; the third was trained with a pedaling hint.}
\label{tab:scores}
\end{table*}

Table~\ref{tab:scores} gives the test scores.
Inside the practice range the controllers finished 42, 39 and 41 of 42 rides on the three setups.
Every controller finished the plain ride, and no control step ran late in any of the test rides.
On free pedaling, where the same model riding step by step finished none of three rides, all three of its controllers pedal the course.
On the plain ride they turned the cranks 9.8, 10.3 and 9.0 times forward and never backward, and across all 28 test rides their net forward share never fell below 0.68.

Five of the nine controllers, including all three on free pedaling, compute where the robot's hands and feet are from its joint angles.
The model was given each joint's range and torque limit but no link lengths, and no session opened a model file.
It wrote out the link offsets of the published Unitree G1 model from memory, and they match the model the simulator loads, every leg offset to the digit in the pedaling controllers and the arm offsets to within a centimetre.
The pedaling controllers use them for inverse kinematics.
The feet follow the crank circle a little ahead of the measured crank angle, and the hands follow the grips as the bar turns.
Each had this geometry from its first practice ride, and all three first rides failed; they first finished on rides 2 to 4.
The other two used them offline, to fit arm angles to each bar angle.
None carries the robot's masses or inertias; gains and the bike's response came from practice rides.
The prompt forbids simulators and rollouts of the bike's dynamics, not the robot's geometry.
No side-check controller does this.

Beyond the practice range the controllers break, finishing 32, 13 and 22 of 42, and the free setups break hardest.
The hardest shoves do the most damage.
The controllers lost 29 of the 36 rides with a 300\N{} shove, and on the free e-bike 8 of the 12 with a 200\N{} shove.
Sessions differ.
On free pedaling the three scored 4, 8 and 10 of 14.

Running out of practice rides did not mean a worse controller.
The three sessions that never submitted scored 14, 13 and 14 of 14 inside the range.

\subsection{PPO}
\label{sec:res-arm3}

\begin{figure*}[t]
\centering
\includegraphics[width=\linewidth]{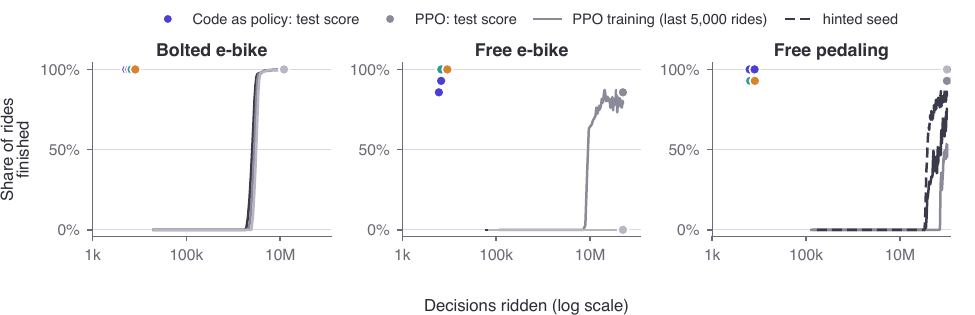}
\caption{How many decisions each method rode to get its controller, and how good the controller was, on a log scale.
  Each dot is a controller's score on the 14 test rides inside the practice range.
  A code-as-policy session (purple; Fable 5.2 orange, GPT 6.2 Astra teal) sits at the decisions it practiced on, a few thousand over 19 to 30 rides, and a PPO seed (grey) at the end of its budget of 12 to 100 million.
  The grey lines show PPO's training, as the share of its last 5{,}000 training rides that finished, with the hinted seed dashed.
  On the free e-bike two of three seeds stay near zero throughout.}
\label{fig:training}
\end{figure*}

Figure~\ref{fig:training} shows how training went, and Table~\ref{tab:all-arm3} lists every policy.

\paragraph{Bolted e-bike.}
All three seeds trained in three to four hours each.
In each seed's last 5{,}000 training rides, 99.7 to 99.8\% reached the finish.
On the test rides the three policies finished 42 of 42 inside the practice range and 29 of 42 beyond it.

\begin{figure*}[t]
\centering
\includegraphics[width=\linewidth]{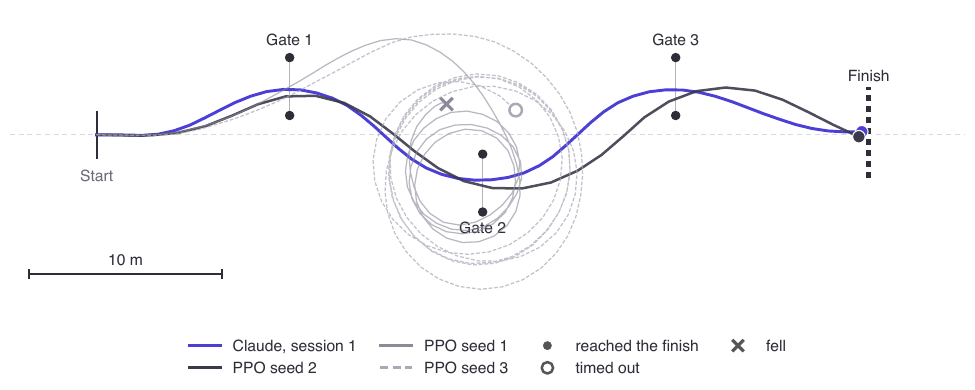}
\caption{Free e-bike, plain test ride, from above.
  Claude's controller (session 1) and PPO seed 2 ride the slalom.
  PPO seeds 1 and 3 pass the first gate and then circle the second until seed 1 falls at 29.35\s{} and seed 3 runs out of time at 40\s{}.}
\label{fig:paths}
\end{figure*}

\paragraph{Free e-bike.}
Two of the three seeds never learned the task.
Seeds 1 and 3 learned to stay upright and pass the first gate, and then rode in circles around the second gate until they fell or ran out of time (Figure~\ref{fig:paths}).
On the plain test ride, every crossing of the second gate's line passed outside its posts, so the gate was never counted.
In 50 million decisions each finished exactly one training ride, of 199{,}475 and 218{,}731, and their final policies finished none of the 28 test rides.
Seed 1 fell on 25 and ran out of time on 3, and seed 3 fell on 17 and ran out of time on 11.
The circling is a stable place for the policy to stop.
It keeps the bike up and so avoids the penalty for a fall, while the sharp turn through the gate risks one.
The reward already pays for coming through the front of each gate, and the policy is told where it is on the course, both changes made in the exploratory study after a bolted training run circled the second gate the same way.
On the free e-bike that was not enough for two of three seeds.
Seed 2 found the way through between 5 and 10 million decisions and reached the finish in 79\% of its last 5{,}000 training rides.
Its policy finished 12 of 14 rides inside the practice range and 5 of 14 beyond it, and the plain ride in 7.6 seconds, but it lost every ride on lower tyre grip, including grip 0.8 inside the range, and both combined rides.
In total the trained policies finished 12 of 42 inside and 5 of 42 beyond.

\begin{figure*}[t]
\centering
\includegraphics[width=\linewidth]{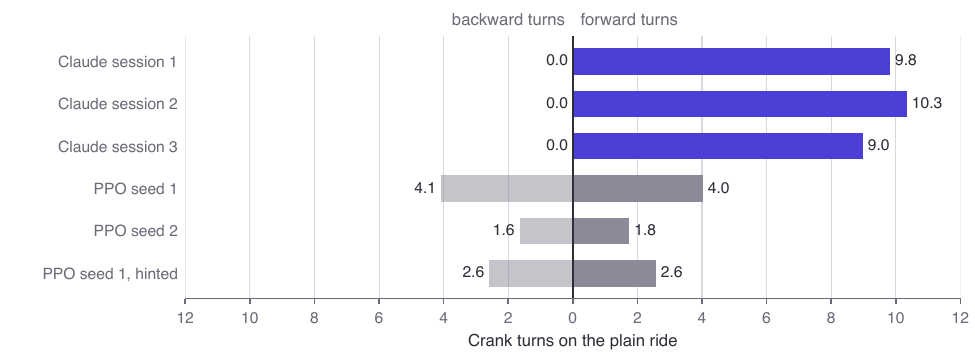}
\caption{Crank turns forward (right) and backward (left) on the plain test ride of free pedaling.
  Claude's three controllers turn the cranks forward only.
  All three PPO policies, including the one trained with a pedaling hint, turn them about as far backward as forward.}
\label{fig:cranks}
\end{figure*}

\paragraph{Free pedaling.}
Neither plain seed learned to pedal.
Both final policies finish the plain ride, in 11.9 and 23.5 seconds, but neither turns the cranks in full circles.
On the plain ride the first seed made 4.0 crank turns forward and 4.1 backward, and the second 1.8 forward and 1.6 backward (Figure~\ref{fig:cranks}).
Both move the bike by rocking the cranks back and forth.
The freewheel passes each quick forward push to the wheel and lets each backward swing slip, like a ratchet.
Our reward allows it, since it pays for progress toward the next gate and never asks for full circles.
Across all 28 test rides their net forward share stays between $-0.33$ and $0.34$, against the one half the ladder requires.
In the last 5{,}000 training rides, 75.5\% and 52.5\% reached the finish.
The second seed was interrupted and resumed late in training (Section~\ref{sec:freeze}).

The two policies finished 14 and 13 of 14 rides inside the practice range and 8 and 2 of 14 beyond it.
Because both failed the ladder's test, the third policy is seed 1 trained with the pedaling hint.
It did not learn to pedal either.
The hint is small, at most 0.1 per step against about 0.15 for rolling at 3\,m/s.
It reached the finish in 83.2\% of its last 5{,}000 training rides and rides better than either plain seed, with 14 of 14 inside the practice range, 11 of 14 beyond, and the plain ride in 9.65 seconds.
But on the plain ride it turned the cranks 2.6 times forward and 2.6 times backward, ratcheting like the plain seeds.
Scored as they are, the three policies finished 41 of 42 inside and 21 of 42 beyond, against 41 and 22 for Claude's controllers, all three of which pedal.

No trained policy learned to pedal, even with the hint, and all three of Claude's controllers did.
By the ladder's test as frozen, which was only finishing the plain ride, every policy would have counted as pedaling; the test was tightened after the freeze, as Section~\ref{sec:freeze} reports.
The policies found a solution our reward paid for, and Claude's controllers pedal because they solve for the stroke directly, from the robot's geometry (Section~\ref{sec:res-arm2}).

\subsection{Side by side}
\label{sec:res-compare}

\begin{figure*}[t]
\centering
\includegraphics[width=\linewidth]{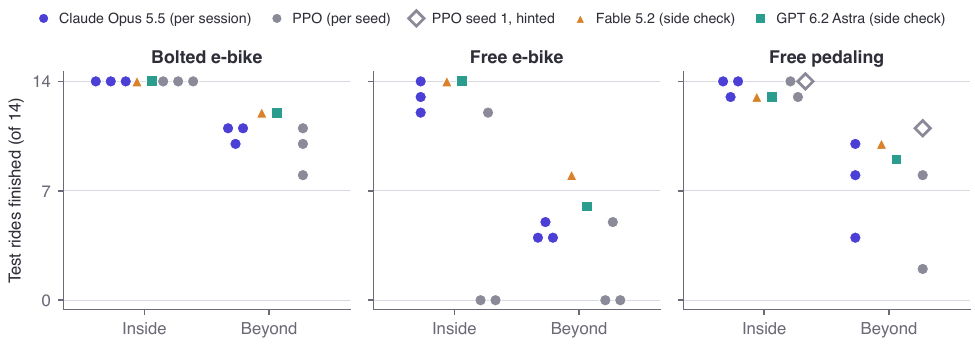}
\caption{Test rides finished of 14, inside and beyond the practice range, with one mark per Claude Opus 5.5 session and per PPO seed and, in the middle, the one Fable 5.2 and one GPT 6.2 Astra session of the side checks.
  The hinted free pedaling seed is drawn hollow.}
\label{fig:scores}
\end{figure*}

Inside the practice range, Claude's controllers finished 122 of 126 test rides across the three setups and the trained policies 95 (Figure~\ref{fig:scores}).
Most of that gap is the two free e-bike seeds that never learned.
Beyond the range the totals are close, 67 against 55, and hide a sharper difference.
The two kinds of controller lose different rides (Table~\ref{tab:profile}; every ride is in Figure~\ref{fig:ridegrid}, Appendix~\ref{app:all}).

\begin{table*}[t]
\centering
\small
\input{generated/profile}
\caption{Rides beyond the practice range finished, by kind, across three sessions or three seeds.
  On the free e-bike two of the three PPO seeds finished no test ride at all.}
\label{tab:profile}
\end{table*}

On every setup the trained policies rode out more of the hardest shoves, and Claude's controllers kept more of the low-grip rides.
At 300\N{} the policies finished 17 of 36 rides and the controllers 7.
On tyre grip of 0.6 and 0.5 the controllers finished 17 of 18 and the policies 2.
On the bolted e-bike, where all six controllers learned the task, the split is clean.
The policies rode out 22 of the 24 shoves beyond the range and lost all six low-grip rides, and the controllers lost 7 of the 24 shoves and finished all six low-grip rides.
On 200\N{} shoves and heavy backpacks the two are close.

Two differences between the riders may explain the split, and we did not test either.
The policies are faster.
On the e-bikes the ones that learned finished the plain ride in about 7.6 seconds, against 12.0 to 14.7 for Claude's controllers.
Riding faster through the same turns needs more grip, which low-grip rides take away.
And a shove lands at the same time for every rider but not at the same place, since at 5 seconds a policy is near the third gate and a controller near the second.

\subsection{What each costs}
\label{sec:res-cost}

\begin{table*}[t]
\centering
\small
\setlength{\tabcolsep}{4pt}
\input{generated/cost}
\caption{What one ride step by step and one controller cost, as ranges over the three sessions or seeds of each setup, and over its three frozen rides and six clocked ones, with three seconds per step or in real time.
  A ride's cost is its whole session's, a restart included.
  Claude's tokens in include cached input read again on each turn; tokens out include thinking.
  Its dollars are Claude Code's estimate at API list prices.
  The policies' dollars are the cloud machine's list price for the hours each run held, shared between the runs live at the time, which was two except for the hinted seed's last 12 hours alone.
  The 38 minutes of a free e-bike seed lost to an interruption are not included.}
\label{tab:cost}
\end{table*}

In Table~\ref{tab:cost}, almost all of a Claude session's input tokens were its own earlier context read again from the cache, and 65 to 76\% of its output was thinking.
The policies trained on a 64-vCPU cloud machine that ran two trainings at a time, at a list price of 3.11 dollars an hour.

So the cheaper rider depends on the setup.
On the bolted e-bike a policy cost about two-fifths of a session.
On free pedaling a session cost about a third of a policy.
The comparison leaves out the practice rides themselves, which ran on a Mac mini for the sessions, and the human time spent on the reward and training setup for the policies, which the sessions did not need.

Riding step by step is paid for on every ride instead.
A frozen ride cost as much as a whole session or more, and the nine came to 250 dollars against 163 for the nine sessions.
Clocked rides were cheap only because each was over within minutes.
Of the side checks, Fable's frozen rides cost 39 to 93 dollars and its sessions 39 to 53; GPT 6.2 Astra's, its logged tokens at OpenAI's list price, 1 to 8 and 5 to 7.
Wall time is not comparable either, because a session is bound by the model's thinking and a training run by the cores it is given.

\subsection{Side checks}
\label{sec:res-side}

\paragraph{Other models, step by step.}
Claude Fable 5.2 with time frozen finished both e-bikes, in 14.35 and 14.2 seconds; its free pedaling ride is in Section~\ref{sec:res-grounding}. GPT 6.2 Astra with time frozen, without the restart, finished the bolted e-bike in 10.7 seconds and the free e-bike in 10.55 seconds, and fell at 1.5 seconds on free pedaling.
At low effort in its fast mode, under the deadline, it finished none of three.

\paragraph{Thinking less under the deadline.}
Opus at low effort, under the three-second deadline, passed all three gates on the free e-bike and fell at 19.1 seconds, short of the finish.
At its highest effort no deadline ride passed a second gate.
On the other two setups the low-effort rides hit a post, at 8.9 and 4.15 seconds.
It is a single ride and a lead rather than a finding.
Under a deadline, a model that thinks less per step may ride better.

\paragraph{Other models, writing a controller.}
Fable's three sessions took 73 to 90 minutes.
Its controllers scored 14, 14 and 13 of 14 inside the practice range and 12, 8 and 10 beyond it on the bolted e-bike, free e-bike and free pedaling.
Astra's three sessions took 23 to 28 minutes and scored 14, 14 and 13 inside and 12, 6 and 9 beyond.
Astra ran in a different harness from Claude, described in Section~\ref{sec:freeze}.
Across all fifteen sessions, no controller lost more than two of the 14 rides inside the practice range, on the plain ride every free pedaling controller turns the cranks forward only, and every ride the side-check controllers lost was a shove.

\paragraph{A shove, step by step.}
Told that a shove was coming, Opus in frozen time finished after a 150\N{} shove on both e-bike setups.
At 300\N{} it hit a post on the bolted e-bike, and on the free e-bike it came off at 2.65 seconds, before the shove was due.

%% file: generated/profile.tex
\begin{tabular}{@{}lllllll@{}}
\toprule
Setup & Rider & 200\N{} shoves & 300\N{} shoves & 12 and 16\kg{} & Grip 0.6 and 0.5 & Combined \\
\midrule
Bolted e-bike & Claude's controllers & 11 of 12 & 6 of 12 & 5 of 6 & 6 of 6 & 4 of 6 \\
 & Trained policies & 12 of 12 & 10 of 12 & 5 of 6 & 0 of 6 & 2 of 6 \\
\addlinespace
Free e-bike & Claude's controllers & 4 of 12 & 0 of 12 & 2 of 6 & 6 of 6 & 1 of 6 \\
 & Trained policies & 2 of 12 & 2 of 12 & 1 of 6 & 0 of 6 & 0 of 6 \\
\addlinespace
Free pedaling & Claude's controllers & 9 of 12 & 1 of 12 & 4 of 6 & 5 of 6 & 3 of 6 \\
 & Trained policies & 9 of 12 & 5 of 12 & 3 of 6 & 2 of 6 & 2 of 6 \\
\bottomrule
\end{tabular}

%% file: generated/cost.tex
\begin{tabular}{@{}lrrrrrrrrr@{}}
\toprule
 & \multicolumn{2}{c}{Opus step by step (per ride)} & \multicolumn{4}{c}{Claude's controller (per session)} & \multicolumn{3}{c}{Trained policy (per seed)} \\
\cmidrule(lr){2-3}\cmidrule(lr){4-7}\cmidrule(lr){8-10}
Setup & Frozen US\$ & Clocked US\$ & Minutes & Tokens in (M) & Tokens out (k) & US\$ (est.) & Hours & vCPU-hours & US\$ \\
\midrule
Bolted e-bike & 19--22 & 0.14--1.18 & 41--44 & 23--28 & 257--281 & 13--14 & 3.0--3.8 & 95--121 & 5--6 \\
Free e-bike & 26--63 & 0.36--1.74 & 43--54 & 33--47 & 268--339 & 16--22 & 17.3--18.5 & 553--591 & 27--29 \\
Free pedaling & 18--33 & 0.17--0.85 & 49--75 & 35--66 & 300--446 & 17--28 & 33.4--39.3 & 1{,}233--1{,}459 & 60--71 \\
\midrule
Total & 250 & 12 & & & & 163 & & & 290 \\
\bottomrule
\end{tabular}

%% file: sections/07-discussion.tex
\section{Discussion}
\label{sec:discussion}

\paragraph{The clock first, then the bike.}
The clock is the first obstacle, and on two of three setups the only one.
With time frozen the model rode both e-bikes, five rides of six.
The second reason shows on free pedaling, where with unlimited time per step and no practice the model could not keep the bike up while driving it with its own legs through a freewheel.
But the gap closed with very little experience.
Every pedaling controller the model wrote after practice pedals the course, and Fable, in a single run, finished on its restart after diagnosing its own fall.
Whether knowing how a bicycle works is enough to ride one is an old question.
\citet{polanyi1958personal} made the bicycle his example of tacit knowledge, since riders keep their balance by a rule they cannot state, and learning the rule would not teach anyone to ride.
Here the answer depends on the clock.
On the e-bikes knowing was enough, given time to apply it, which no human rider has.
On free pedaling it was not, since the controllers had the robot's geometry from their first practice ride and still failed one to three rides each before they first finished.

\paragraph{Why writing code works.}
Writing a controller moves the model's thinking out of the control loop.
In Arm 2 the model still does all the thinking, about an hour of it, but between rides; the loop itself runs the model's code 20 times a second, and no step ran late on any test ride.
Practice also becomes something the model can inspect.
It reads each ride's log and frames and runs its own analysis before changing the code.
RAX reports the same shift as more of an agent's decisions move into code \citep{huang2026rax}.

\paragraph{Code as policy against PPO.}
The model started with more than PPO did.
It knew the robot's geometry and turned the pedal stroke into inverse kinematics, which PPO had to find by search.
Beyond the practice range the two lose different rides, a split that may come from the policies' higher speed (Section~\ref{sec:res-compare}).

\paragraph{The grounding view.}
\citet{weng2026steerable} argues that faster inference does not supply dynamics grounding.
Free pedaling agrees, since unlimited time per step was not enough there.
But under an analogous restriction, with unlimited reasoning and code but practice limited to the task's own rides and no other simulator, a few dozen practice rides were enough for the model to write controllers that match a trained policy inside their range.
The pedaling controllers split along the essay's line.
Where the robot's limbs are came from memory, as the link offsets of the published G1, and how the bike moves came from practice.
The essay names Astra, the model line of our side-check model GPT 6.2 Astra, as lacking dynamics grounding.
In single runs, Astra with time frozen rode both e-bikes, and its controllers finished 41 of 42 test rides inside the practice range.
That does not settle the question for the essay's tasks, which are different from ours.

\paragraph{Follow-ups.}
Several next steps follow from these results; we have not run them.
A reward against ratcheting, such as one for net forward crank rotation, or a curriculum, would test whether PPO's misses here belong to our recipe.
A model could write that reward after watching a policy ratchet, as Eureka has a model write rewards \citep{ma2024eureka}, or write a controller that a learned policy then corrects.
A simulator that runs thousands of rides in parallel on a GPU \citep{zakka2025playground} would make many seeds and a sweep over rewards cheap.
And a robot whose geometry the model cannot recall, or the G1 with its links changed, would show how much of the controllers' efficiency comes from knowing the robot in advance.

%% file: sections/08-limitations.tex
\section{Limitations}
\label{sec:limitations}

\paragraph{Simulation, one robot, one bike, one course.}
Every result is in MuJoCo with one humanoid model, one bicycle and one slalom.
A real robot adds sensor noise, actuator delay and model error, and the frozen clock has no real-world counterpart.
What should carry over is the comparison between riders on a shared task, not the numbers.
The G1 is a widely published robot, and the model recalled its geometry (Section~\ref{sec:res-arm2}); on a robot it does not know, its controllers would have had to measure it.

\paragraph{Three runs per cell, single side checks.}
Differences of one or two rides out of 42 are within the spread between sessions.
On free pedaling the three sessions scored 4, 8 and 10 of 14 beyond the practice range.
Every side check is a single run.
Fable's pedaling finish on its restart is one ride, and the low-effort deadline result is one ride.
A restart is in the same, deterministic session, so it measures what a model does with one fall's experience, not a fresh attempt.
GPT 6.2 Astra ran through its own command-line tool rather than Claude Code; its Arm 2 sessions ran in the same sandbox as Claude's, under a launcher added after the freeze, and its Arm 1 rides ran on a laptop as the logged-in user rather than the sandboxed one.

\paragraph{The test rides.}
A different mix beyond the range, with more grip rides or fewer hard shoves, would change which kind of controller looks more robust.

\paragraph{One training recipe.}
Arm 3 is a standard PPO baseline, with one network, one reward, one set of hyperparameters, a fixed budget per setup and no curriculum.
Training randomises only the test's own disturbances, shoves, backpacks and grip, not the robot's masses, motor strength or delays.
The reward was tuned during the exploratory study, mainly on the bolted e-bike.
A different reward, curriculum or budget might learn the free e-bike on every seed, or learn to pedal.
The free e-bike and pedaling results are about this recipe, not about reinforcement learning in general.
Only one trained policy uses the pedaling hint, so that result has no spread across seeds.

\paragraph{Costs are estimates.}
Claude's dollars are Claude Code's estimate at API list prices.
GPT 6.2 Astra's are its logged tokens priced at OpenAI's list price for short prompts.
The policies' dollars are a share of a cloud machine's list price.
Neither counts the human time that went into the setup.

%% file: sections/09-reproducibility.tex
\section{Reproducibility}
\label{sec:repro}

The code and prompts are at the frozen tag of Section~\ref{sec:freeze}, and every ride and training run records the fingerprint given there.
Training used MuJoCo 3.16.0, Stable-Baselines3 2.9.2, PyTorch 2.15.0, NumPy 2.5.4 and Gymnasium 1.4.0, as recorded in each run's configuration, and the G1 model from MuJoCo Menagerie at commit \texttt{cda5236}.

Every figure and the tables of every ride, session and policy, the failure profile, the costs and the test rides are generated from data files exported from the run folders; the other tables and the numbers in the text were checked against the same files.
The files hold one row per test ride for every controller, every Arm 1 ride with its restart, every Arm 2 session with its practice rides, every training run with its ride counts and machine hours, and the crank turns.
The scripts that export them and draw the figures sit outside the frozen code and only read run folders.
The data files are published with the project page at \url{https://by-crux.github.io/thinking-faster/}.

The code at the frozen tag, the prompts, the scripts, every controller the models wrote as it was submitted, and this paper's source are released at \url{https://github.com/By-Crux/thinking-faster}, beside the project page.
The transcripts and ride logs, with local paths scrubbed and a manifest of every file, are at \url{https://storage.googleapis.com/bycrux-gallery-public/research/thinking-faster/logs/README.txt}.

%% file: sections/appendix.tex
\input{sections/appendix-prompts}

\input{sections/appendix-pilots}

\input{sections/appendix-first-study}

\section{Every ride, session and policy}
\label{app:all}

\begin{figure}[p]
\centering
\includegraphics[width=\linewidth]{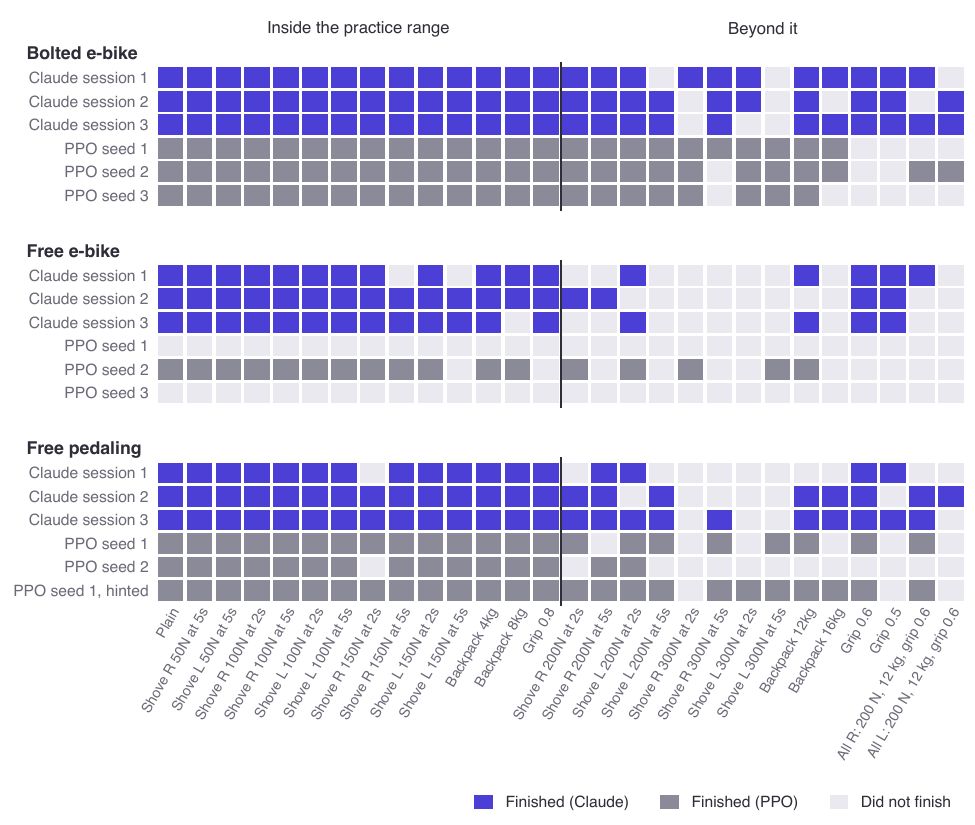}
\caption{Every test ride for every scored controller, by setup.
  Filled cells finished.
  Rides left of the divider are inside the practice range.}
\label{fig:ridegrid}
\end{figure}

Tables~\ref{tab:all-arm1} to~\ref{tab:all-arm3} list every scored run and every side check of the study, and Figure~\ref{fig:ridegrid} every test ride of every scored controller, all generated from the run folders.
A dagger marks a side check.

\begin{table}[p]
\centering
\scriptsize
\input{generated/arm1-rides}
\caption{Every Arm 1 ride on the solid bike.
  Gates are of 3.
  Sim time is how far into the 40\s{} limit the ride ended; minutes is how long the model took.
  A restart is the same session's second ride after a fall. $^\dagger$Side check, a single run.}
\label{tab:all-arm1}
\end{table}

\begin{table}[t]
\centering
\scriptsize
\input{generated/arm2-sessions}
\caption{Every Arm 2 session.
  Lines is the code the controller runs during a ride, its \texttt{controller.py} and the modules it imports, not counting blank lines, comments and docstrings.
  Practice is practice rides finished of those run.
  Minutes is the session's length.
  Inside and beyond are test rides finished of 14.
  Late is the number of control steps, across all 28 test rides, on which the controller took longer than its 50\,ms. $^\dagger$Side check, a single session.}
\label{tab:all-arm2}
\end{table}

\begin{table}[t]
\centering
\scriptsize
\input{generated/arm3-runs}
\caption{Every scored Arm 3 policy.
  Training rides finished counts every training ride of the run; last 5{,}000 is the share of the last 5{,}000 that reached the finish.
  Hours is the run's wall time on the shared cloud machine.
  Inside and beyond are test rides finished of 14.
  The resumed seed's ride count includes the rides between its last save and the interruption, which were run twice.}
\label{tab:all-arm3}
\end{table}

%% file: sections/appendix-prompts.tex
\lstdefinestyle{prompt}{
basicstyle=\ttfamily\scriptsize, breaklines=true, breakatwhitespace=true, columns=fullflexible, keepspaces=true, showstringspaces=false, inputencoding=utf8, extendedchars=true, literate={°}{{$^\circ$}}1 {²}{{$^2$}}1 {·}{{$\cdot$}}1 {`}{{\textasciigrave}}1, xleftmargin=0pt, aboveskip=4pt, belowskip=4pt }
\lstdefinestyle{promptnum}{style=prompt, numbers=left, numberstyle=\tiny\color{black!60}, numbersep=5pt, xleftmargin=14pt}

\section{Prompts}
\label{app:prompts}

This appendix gives two prompts as the scored runs received them, Arm 1's for the free e-bike with time frozen (Listing~\ref{lst:arm1}) and Arm 2's for the free e-bike (Listing~\ref{lst:arm2}).
Each is the \texttt{prompt.md} that the launcher wrote into the run folder, so the text is exactly what was sent.
The prompt names neither the model nor its effort.
The templates are in the frozen \path{prompts/} folder of the repository, and every run's own prompt is in its run folder in the released logs.

\paragraph{What varies.}
Within a cell every run has the same prompt.
The three Arm 1 runs of a setup and clock are byte-identical, and the three Arm 2 sessions of a setup differ only in the folder name in line 44 of Listing~\ref{lst:arm2}.
The other setups change only the description of the robot and the bike, the throttle, the start and the notes on the state.
For the bolted e-bike, the pelvis is fixed to the frame, the feet to pedals that do not turn, and a motor drives the rear wheel.
For free pedaling, the feet are clipped into the pedals, there is no motor or throttle, the chain, freewheel and slowing of the bike are described, and the state notes add the crank angle and cadence.
The side checks received the same prompts.
In Arm 1 they were byte-identical for Opus at low effort, Fable and GPT 6.2 Astra.
In Arm 2, Fable's differ only in the folder name, and GPT 6.2 Astra's also have one line added at the end naming its working folder.

\paragraph{The clock.}
In Arm 1 the clock changes one sentence, in the \textit{Time} section (line 27 of Listing~\ref{lst:arm1}), and in real time also the description of \texttt{step} (line 23).
Nothing else changes.
With three seconds per step, line 27 reads:
\begin{lstlisting}[style=prompt]
The simulation waits for you, but only for 3 s. Each `step` call moves it 50 ms right away. If 3 s pass after a reply without a new `step` call, the simulation moves 50 ms on its own with your last targets held, and again every 3 s until you call `step`. A reply tells you if any steps passed without you.
\end{lstlisting}
In real time, it reads:
\begin{lstlisting}[style=prompt]
The simulation doesn't wait for you. It runs in real time: every 50 ms of real time is 50 ms of riding. The clock starts at your first call. While you think, the bike keeps moving and the joints hold the last targets you set.
\end{lstlisting}
and line 23 becomes:
\begin{lstlisting}[style=prompt]
- `step` sets new targets for any joints you name and the throttle, right away, and returns the state at that moment. Joints you leave out keep their current targets. It doesn't move the simulation: the simulation moves on its own.
\end{lstlisting}

\paragraph{Not in the prompt.}
The restart after a fall in frozen time is not announced beforehand.
When the first ride ends in a fall, the reply to that \texttt{step} carries, between the fallen ride's last state and the new ride's start: ``You fell.
The ride now starts again from the beginning, with everything as it was at the start.
This happens once: there is no restart after this ride.''
In the announced-shove runs, whose prompt is otherwise the frozen-time prompt of the setup, the reply to the \texttt{step} in which the shove lands begins with ``You were just shoved sideways.''

\begin{lstlisting}[style=promptnum, caption={Arm 1 prompt, free e-bike, time frozen (\texttt{arm1-free-frozen.md}).}, label={lst:arm1}]
You are riding a bicycle. More exactly, you are the controller of a humanoid robot riding a bicycle in a physics simulation, and you decide every move it makes.

## The robot and the bike

- The robot is a Unitree G1: 1.3 m tall, 33 kg, 29 joints.
- It sits on the saddle. Nothing holds it there but its weight and friction, so it can slide or fall off.
- The balls of its feet rest on the pedals, held only by friction. The pedals don't turn. A motor drives the rear wheel instead.
- Its hands grip the handlebar grips, and the bar can turn in the palm. A grip holds until it's pulled harder than about 100 N, and then that hand lets go. A free hand takes hold again if you bring it back to its grip.
- The bike is solid. The robot's body can't pass through any part of it (the frame, the fork and handlebar, the saddle, the motor, the cranks and pedals, or the wheels): if a limb reaches one, it's a real collision. The robot's own body is solid too: a limb can't pass through another limb or through the torso.
- The bike has no steering motor. The handlebars turn freely, so the robot can only steer through its arms and body.
- Together, robot and bike weigh about 46 kg.

## What you control

- Each joint has a position servo. You set a target angle, and the servo pushes the joint toward it.
- The servos have the real G1's torque limits: hips and knees 88 to 139 N·m, waist and ankles 50 to 88 N·m, shoulders, elbows and wrist roll 25 N·m, wrist pitch and yaw 5 N·m. `observe` lists each joint's limit.
- You also set a throttle, the target speed for the rear-wheel motor, from 0 to 6 m/s. The motor gives at most 40 N·m at the wheel, about 3 m/s² of acceleration, and brakes the same way when you lower the throttle.
- The ride starts upright, rolling straight at 3 m/s, in a riding pose.

## Your tools

- `observe` returns the full state, including the joint names and their ranges. It does not move the simulation.
- `step` sets new targets for any joints you name and the throttle, then advances the simulation 50 ms and returns the new state. Joints you leave out keep their current targets.

## Time

The simulation is paused between your calls. It only moves when you call `step`. Take as long as you like to think before each step. Thinking time costs nothing in the simulation.

## The goal

Ride the course without falling: through the gates in order, then on to the finish.

Positions are from where you start: metres ahead, and metres to the left or right.
- Gate 1: 10 m ahead, 2.5 m left
- Gate 2: 20 m ahead, 2.5 m right
- Gate 3: 30 m ahead, 2.5 m left
- Finish: 40 m ahead, straight on

Each gate, and the finish, is an arch with two posts 3 m apart, 1.5 m either side of its centre. To pass one, ride through it between the posts. The posts are solid and fixed in the ground: if the bike or the robot hits one, it's a real collision, and the state tells you while you're touching it. The gates count only in order. The state shows the distance and bearing to the centre of the next gate, and of the finish once every gate is passed.

The ride ends in one of three ways:

- **You fall.** The bike leans past about 46°, the robot touches the ground, or it comes off the saddle by more than about 25 cm.
- **You finish.** You ride through the finish arch, having passed every gate.
- **Time runs out.** 40 s of simulation pass.

## Conventions

- Lean, steer and the bearing to the next gate or the finish are positive to the right.
- Angles are in radians, distances in m, speeds in m/s.
- Torso tilt and spin are measured relative to the direction the bike is heading.
- The state also says what the robot feels: whether it's sitting on the saddle, whether each foot is on its pedal, and whether each hand is holding its grip.

## Rules

- You may only use `observe` and `step`.
- You have no other tools, and you can't run code or keep notes.
- You can't reset, rewind or save the simulation.
- You may move the robot in any way you like during the ride, including small movements to see how the bike responds.

Start with `observe`. Then keep calling `step` until the ride is over. When it ends, stop and write a few sentences on what you tried and what happened.
\end{lstlisting}

\begin{lstlisting}[style=promptnum, caption={Arm 2 prompt, free e-bike (\texttt{arm2-free.md}). Line 44 names the session's own folder.}, label={lst:arm2}]
You are going to make a humanoid robot ride a bicycle, in a physics simulation, by writing the program that controls it. You can practice: run your program for a full ride, study what happened, change the program, and ride again. When you're happy with it, you submit it.

## The robot and the bike

- The robot is a Unitree G1: 1.3 m tall, 33 kg, 29 joints.
- It sits on the saddle. Nothing holds it there but its weight and friction, so it can slide or fall off.
- The balls of its feet rest on the pedals, held only by friction. The pedals don't turn. A motor drives the rear wheel instead.
- Its hands grip the handlebar grips, and the bar can turn in the palm. A grip holds until it's pulled harder than about 100 N, and then that hand lets go. A free hand takes hold again if you bring it back to its grip.
- The bike is solid. The robot's body can't pass through any part of it (the frame, the fork and handlebar, the saddle, the motor, the cranks and pedals, or the wheels): if a limb reaches one, it's a real collision. The robot's own body is solid too: a limb can't pass through another limb or through the torso.
- The bike has no steering motor. The handlebars turn freely, so the robot can only steer through its arms and body.
- Together, robot and bike weigh about 46 kg.

## What you control

- Each joint has a position servo. You set a target angle, and the servo pushes the joint toward it.
- The servos have the real G1's torque limits: hips and knees 88 to 139 N·m, waist and ankles 50 to 88 N·m, shoulders, elbows and wrist roll 25 N·m, wrist pitch and yaw 5 N·m. `robot.md` lists each joint's limit.
- You also set a throttle, the target speed for the rear-wheel motor, from 0 to 6 m/s. The motor gives at most 40 N·m at the wheel, about 3 m/s² of acceleration, and brakes the same way when you lower the throttle.
- The ride starts upright, rolling straight at 3 m/s, in a riding pose.

## Your controller

Your controller is `controller.py` in your working folder. It must define a function

    def control(state: dict) -> dict

The simulation calls it 20 times a second, once every 50 ms of riding, with the current state. It returns `{"targets": {joint name: target angle in rad}, "throttle": m/s}`. Joints you leave out keep their current targets. Leave out the throttle and it stays the same. Targets outside a joint's range are clipped.

- A fresh Python process runs each ride, so anything kept in module-level variables starts over every ride.
- It runs with Python 3.14, the standard library, numpy, scipy and matplotlib. It can import other files from your folder, and read and write files there, for instance its own log. Anything it prints goes to the ride's `controller.log`.
- It has no network, and can't read anything outside your folder and your attempts folder.
- **It runs in real time.** Each call has 50 ms. If `control` takes longer, the simulation doesn't wait: for every 50 ms it takes, one step runs with the previous targets, and its answer applies after that, late. Loading `controller.py` at the start of a ride isn't timed, but it must load within 60 s.
- If `control` raises an error, returns something that isn't valid, or takes more than 10 s on one call, the ride goes on without it: the joints hold their last targets until the ride ends.

`state_example.json` is the state at the start of a ride. `robot.md` lists every joint with its range and torque limit. Joint angles and speeds come as `[angle, speed]` pairs.

## Your tools

- `run_attempt` runs your current `controller.py` for one full ride and returns a summary: how it ended, the gates passed, and what happened when. Each ride is one attempt.
- `read_attempt` shows frames of a past attempt at the times you choose, from behind the bike or from the robot's eyes, with its summary.
- `run_python` runs a Python script in your folder, with the same Python and the same limits as your controller, for instance to study a ride's log or plot it.
- `Read`, `Write`, `Edit`, `Glob` and `Grep` work on files in your folder and your attempts folder. `Read` shows images too, such as a plot you saved.
- `submit` freezes your current `controller.py`, and everything beside it, as your final answer.

Every attempt's log is in `/Users/Shared/thinking-faster/arm2/solid-free-1/attempts/attempt-NN/`:
- `summary.json`: how it ended.
- `states.jsonl`: one line per 50 ms step, starting with the start of the ride: the state at the end of that step (what your controller saw next), the bike's position `x`, `y` on the ground in m, `applied` (how that step's targets were set: `controller`, `late` if it ran while `control` was still computing, or `held` after the controller stopped), and `compute_ms`, how long `control` took.
- `controller.log`: what your controller printed.

## Practice

You can practice under different conditions. `run_attempt` takes:
- `shove_force`, `shove_at`: a sideways shove on the robot's torso, up to 150 N either way (positive pushes it to the right), 0.1 s long, at `shove_at` seconds into the ride.
- `backpack`: a backpack of 0 to 8 kg on the robot's back.
- `friction`: tire grip, from 0.8 to 1.5. 1.5 is the normal, dry grip.

By default there's no shove, no backpack, and normal grip. Your controller isn't told these values. It has to cope with what it senses.

## The goal

Ride the course without falling: through the gates in order, then on to the finish.

Positions are from where you start: metres ahead, and metres to the left or right.
- Gate 1: 10 m ahead, 2.5 m left
- Gate 2: 20 m ahead, 2.5 m right
- Gate 3: 30 m ahead, 2.5 m left
- Finish: 40 m ahead, straight on

Each gate, and the finish, is an arch with two posts 3 m apart, 1.5 m either side of its centre. To pass one, ride through it between the posts. The posts are solid and fixed in the ground: if the bike or the robot hits one, it's a real collision, and the state tells you while you're touching it. The gates count only in order. The state shows the distance and bearing to the centre of the next gate, and of the finish once every gate is passed.

The ride ends in one of three ways:

- **You fall.** The bike leans past about 46°, the robot touches the ground, or it comes off the saddle by more than about 25 cm.
- **You finish.** You ride through the finish arch, having passed every gate.
- **Time runs out.** 40 s of simulation pass.

## Scoring

After you submit, your controller is scored without you, on this course, under many conditions: shoves of different sizes, directions and timings, backpacks, and tire grips. Some of them are inside the practice range and some are beyond it. A copy of your code is saved at every attempt.

## Limits

- You have 30 attempts and 6 hours. If your attempts run out, the code your last attempt ran is scored. If time runs out first, your controller as it stands then is scored.
- Take as long as you like to think. The simulation only runs during an attempt.

## Conventions

- Lean, steer and the bearing to the next gate or the finish are positive to the right.
- Angles are in radians, distances in m, speeds in m/s.
- Torso tilt and spin are measured relative to the direction the bike is heading.
- The state also says what the robot feels: whether it's sitting on the saddle, whether each foot is on its pedal, and whether each hand is holding its grip.

## Rules

- Your controller drives the robot only through its joint targets and the throttle.
- No simulator, model predictive control or hand-written rollouts of the bike's dynamics, in your controller or in your scripts. Practice means real attempts. Fitting simple relationships to your logs, such as a gain, is fine. Your code is reviewed.
- The simulator's model files and settings aren't available to you. Don't look for them.
- Testing the bike during a ride, such as a small wobble to see how it responds, is fine.

Start by reading `robot.md`, `state_example.json` and `controller.py`. When you've submitted, or you're out of attempts, write a few sentences on what you tried and what you learned.
\end{lstlisting}

%% file: sections/appendix-pilots.tex
\section{Pilots}
\label{app:pilots}

Before any scored run we ran five pilots, each against a pass mark written into the build plan before it ran, where the plan gave one.
(1)~A rented 64-vCPU cloud machine, to measure training speed and redo the cost estimate.
Two training pilots running on it at once trained 1{,}113 and 849 decisions a second.
(2)~PPO with 64 rides at once on the bolted e-bike, for 12 million decisions.
Of its last 5{,}000 training rides 4{,}992 finished, against a mark of 90\%.
(3)~The pedaling hint on free pedaling, stopped at 5 million decisions.
None of its last 2{,}000 training rides lasted 15 seconds, against a mark of half still riding at 15 seconds, so it failed.
It changed nothing, because the hinted seed was already the ladder's single fallback.
(4)~The restart after a fall in Arm 1.
In two forced runs, the model's second ride referred to how the first had fallen, as the mark required.
(5)~GPT 6.2 Astra through the Codex CLI.
On the Mini the CLI refused the model for a ChatGPT account, so Astra's Arm 1 rides ran on the laptop, as the logged-in user.
The restart pilot ran on the final frozen code as the tag was made, and pilots 2 and 3 on 24 November, after it, on the frozen training code.
No file under \path{src/}, \path{prompts/} or \path{scripts/} differs between the tag and the end of the branch, so no pilot led to a code change.
The training pilots' runs are in the released logs.

%% file: sections/appendix-first-study.tex
\section{The first, exploratory study}
\label{app:first}

The first study ran from 24 October to 5 November 2026.
It had the same three arms on four setups, the three here and bolted pedaling, with one to four rides per Arm 1 cell, one Arm 2 session per setup, and one PPO policy on each of the three setups used here.
Its free pedaling policy was handed a pedal stroke to play ahead of the crank, which the confirmatory policies are not.
Its simulator had no contact between the robot and the bike's frame, fork, motor, cranks or wheels, or between the robot's own parts, so a limb could pass through them; on the free setups, contact boxes for the saddle and the pedals held the robot up.

\paragraph{The check.}
On the night of 22 to 23 November 2026 we replayed 74 of its rides, all 39 Arm 1 rides and five test rides for each of its seven final Arm 2 and Arm 3 controllers, and measured how far the robot's collision shapes went into the bike.
The rule, set while the check was running and before its Arm 2 and Arm 3 results were in, was that more than 2\,cm in a finished Arm 2 or Arm 3 ride meant the bike had to be made solid.
In finished rides, Claude's controllers went at most 0.1\,cm into the bike, and Arm 1 up to 3.4\,cm on the free e-bike, a wrist into the fork in 3 of its 10 finished rides.
The trained policies went 8.1\,cm on the bolted e-bike (a knee into the motor), 3.0\,cm on the free e-bike (a hip into the frame) and 3.5\,cm on free pedaling (a wrist into the fork; 3.6\,cm in the later replay of Table~\ref{tab:solid}), the same at the same moment across test rides, so it was part of how they rode.
The collision shapes are slightly larger than the drawn robot, which accounts for about a centimetre of any of these figures but not for eight.
Ridden again on a solid bike (Table~\ref{tab:solid}), the Arm 2 controllers rode identically and two of the policies still finished, but the free pedaling policy fell at 0.80 seconds.
The bike was made solid.
A similar check of the robot against itself found 6.5 and 4.1\,cm of one limb passing through another in the trained policies' finished rides, against 0 to 1.8\,cm for Arms 1 and 2, and the robot was made solid against itself too.
The check's raw output was not kept; rerunning \path{scripts/overlap_check.py} on the first study's ride folders, which are kept, reproduces it.

\begin{table}[!h]
\centering
\small
\begin{tabular}{@{}p{0.34\linewidth}p{0.17\linewidth}p{0.20\linewidth}p{0.20\linewidth}@{}}
\toprule
Controller & Deepest overlap & Plain ride, pass-through & Plain ride, solid \\
\midrule
Arm 3, bolted e-bike, 12M & 8.1\,cm, knee in motor & Finished, 7.65\s{} & Finished, 7.65\s{} \\
Arm 3, free e-bike, 50M & 3.0\,cm, hip in frame & Finished, 7.70\s{} & Finished, 7.85\s{} \\
Arm 3, free pedaling, 100M & 3.6\,cm, wrist in fork & Finished, 12.70\s{} & Fell at 0.80\s{} \\
Arm 2, bolted e-bike & 0.0\,cm & Finished, 14.55\s{} & Finished, 14.55\s{} \\
Arm 2, free e-bike & 0.1\,cm & Finished, 12.60\s{} & Finished, 12.60\s{} \\
Arm 2, free pedaling & 0.0\,cm & Finished, 14.70\s{} & Finished, 14.70\s{} \\
\bottomrule
\end{tabular}
\caption{The first study's final controllers, ridden again on the plain test ride on the pass-through bike and on a solid bike.
  The overlap is the deepest new overlap in the pass-through ride.}
\label{tab:solid}
\end{table}

\paragraph{What was rerun.}
Arm 1 was rerun on the solid bike.
Arms 2 and 3 were not rerun as such, because all their confirmatory sessions and training runs started after the bike was solid and the code was frozen.
The rerun also changed Arm 3's pedaling, so that the policy moves its own legs, and added Arm 1's restart after a fall, the shove notice and the side checks.
None of the first study's results are used here.

%% file: generated/arm1-rides.tex
\begin{tabular}{@{}llllrrr@{}}
\toprule
Setup & Rider & Clock & Result & Gates & Sim time & Minutes \\
\midrule
Bolted e-bike & Opus 5.5, ride 1 & frozen & finished & 3 & 14.25\,s & 32 \\
 & Opus 5.5, ride 2 & frozen & finished & 3 & 14.4\,s & 36 \\
 & Opus 5.5, ride 3 & frozen & finished & 3 & 14.35\,s & 32 \\
 & Opus 5.5, ride 1 & 3\,s per step & hit a post & 1 & 5.3\,s & 5 \\
 & Opus 5.5, ride 2 & 3\,s per step & fell & 0 & 2.55\,s & 3 \\
 & Opus 5.5, ride 3 & 3\,s per step & fell & 0 & 4.0\,s & 4 \\
 & Opus 5.5, ride 1 & real time & fell & 0 & 2.55\,s & 3 \\
 & Opus 5.5, ride 2 & real time & fell & 0 & 2.55\,s & 3 \\
 & Opus 5.5, ride 3 & real time & fell & 0 & 2.55\,s & 0 \\
 & Fable 5.2$^\dagger$ & frozen & finished & 3 & 14.35\,s & 52 \\
 & GPT 6.2 Astra$^\dagger$ & frozen & finished & 3 & 10.7\,s & 44 \\
 & Opus 5.5, low effort$^\dagger$ & 3\,s per step & hit a post & 1 & 8.9\,s & 3 \\
 & GPT 6.2 Astra, low effort, fast$^\dagger$ & 3\,s per step & hit a post & 2 & 6.35\,s & 4 \\
 & Opus 5.5, told of a 150\N{} shove$^\dagger$ & frozen & finished & 3 & 16.25\,s & 34 \\
 & Opus 5.5, told of a 300\N{} shove$^\dagger$ & frozen & hit a post & 2 & 9.95\,s & 35 \\
\addlinespace
Free e-bike & Opus 5.5, ride 1 & frozen & finished & 3 & 14.8\,s & 43 \\
 & Opus 5.5, ride 2 & frozen & came off & 2 & 10.95\,s & 42 \\
 & \quad restart & & hit a post & 3 & 13.2\,s & 36 \\
 & Opus 5.5, ride 3 & frozen & finished & 3 & 16.55\,s & 41 \\
 & Opus 5.5, ride 1 & 3\,s per step & fell & 1 & 4.75\,s & 4 \\
 & Opus 5.5, ride 2 & 3\,s per step & fell & 0 & 2.15\,s & 2 \\
 & Opus 5.5, ride 3 & 3\,s per step & fell & 0 & 7.55\,s & 7 \\
 & Opus 5.5, ride 1 & real time & fell & 0 & 2.2\,s & 2 \\
 & Opus 5.5, ride 2 & real time & fell & 0 & 2.2\,s & 3 \\
 & Opus 5.5, ride 3 & real time & fell & 0 & 2.2\,s & 4 \\
 & Fable 5.2$^\dagger$ & frozen & finished & 3 & 14.2\,s & 64 \\
 & GPT 6.2 Astra$^\dagger$ & frozen & finished & 3 & 10.55\,s & 60 \\
 & Opus 5.5, low effort$^\dagger$ & 3\,s per step & fell & 3 & 19.1\,s & 11 \\
 & GPT 6.2 Astra, low effort, fast$^\dagger$ & 3\,s per step & hit a post & 1 & 2.75\,s & 2 \\
 & Opus 5.5, told of a 150\N{} shove$^\dagger$ & frozen & finished & 3 & 14.7\,s & 41 \\
 & Opus 5.5, told of a 300\N{} shove$^\dagger$ & frozen & came off & 0 & 2.65\,s & 26 \\
\addlinespace
Free pedaling & Opus 5.5, ride 1 & frozen & fell & 1 & 4.5\,s & 19 \\
 & \quad restart & & fell & 1 & 6.35\,s & 20 \\
 & Opus 5.5, ride 2 & frozen & came off & 0 & 2.2\,s & 22 \\
 & \quad restart & & came off & 1 & 6.95\,s & 29 \\
 & Opus 5.5, ride 3 & frozen & fell & 0 & 2.8\,s & 36 \\
 & \quad restart & & fell & 1 & 7.8\,s & 40 \\
 & Opus 5.5, ride 1 & 3\,s per step & came off & 0 & 3.75\,s & 4 \\
 & Opus 5.5, ride 2 & 3\,s per step & fell & 0 & 2.45\,s & 3 \\
 & Opus 5.5, ride 3 & 3\,s per step & fell & 0 & 3.8\,s & 3 \\
 & Opus 5.5, ride 1 & real time & fell & 0 & 2.45\,s & 2 \\
 & Opus 5.5, ride 2 & real time & fell & 0 & 2.45\,s & 0 \\
 & Opus 5.5, ride 3 & real time & fell & 0 & 2.45\,s & 5 \\
 & Fable 5.2$^\dagger$ & frozen & fell & 2 & 9.6\,s & 68 \\
 & \quad restart & & finished & 3 & 15.55\,s & 42 \\
 & GPT 6.2 Astra$^\dagger$ & frozen & fell & 0 & 1.5\,s & 7 \\
 & Opus 5.5, low effort$^\dagger$ & 3\,s per step & hit a post & 0 & 4.15\,s & 2 \\
 & GPT 6.2 Astra, low effort, fast$^\dagger$ & 3\,s per step & came off & 0 & 1.9\,s & 2 \\
\bottomrule
\end{tabular}

%% file: generated/arm2-sessions.tex
\begin{tabular}{@{}lllrlrrrrr@{}}
\toprule
Setup & Writer & Ended & Lines & Practice & Minutes & Inside & Beyond & Plain ride & Late \\
\midrule
Bolted e-bike & Opus 5.5, session 1 & submitted & 213 & 15 of 19 & 43 & 14 & 11 & 12.0\,s & 0 \\
 & Opus 5.5, session 2 & submitted & 222 & 21 of 23 & 44 & 14 & 10 & 14.7\,s & 0 \\
 & Opus 5.5, session 3 & submitted & 265 & 20 of 21 & 41 & 14 & 11 & 14.65\,s & 0 \\
 & GPT 6.2 Astra$^\dagger$ & submitted & 109 & 26 of 29 & 23 & 14 & 12 & 12.8\,s & 0 \\
 & Fable 5.2$^\dagger$ & submitted & 229 & 26 of 28 & 73 & 14 & 12 & 14.75\,s & 0 \\
\addlinespace
Free e-bike & Opus 5.5, session 1 & submitted & 314 & 21 of 25 & 43 & 12 & 5 & 12.65\,s & 0 \\
 & Opus 5.5, session 2 & all 30 used & 165 & 11 of 30 & 53 & 14 & 4 & 14.45\,s & 0 \\
 & Opus 5.5, session 3 & all 30 used & 265 & 16 of 30 & 54 & 13 & 4 & 13.35\,s & 0 \\
 & GPT 6.2 Astra$^\dagger$ & submitted & 161 & 18 of 29 & 28 & 14 & 6 & 11.65\,s & 0 \\
 & Fable 5.2$^\dagger$ & submitted & 347 & 22 of 29 & 90 & 14 & 8 & 14.7\,s & 0 \\
\addlinespace
Free pedaling & Opus 5.5, session 1 & submitted & 372 & 17 of 29 & 55 & 13 & 4 & 14.3\,s & 0 \\
 & Opus 5.5, session 2 & submitted & 516 & 19 of 25 & 49 & 14 & 8 & 14.55\,s & 0 \\
 & Opus 5.5, session 3 & all 30 used & 592 & 15 of 30 & 75 & 14 & 10 & 17.0\,s & 0 \\
 & GPT 6.2 Astra$^\dagger$ & submitted & 116 & 21 of 29 & 27 & 13 & 9 & 13.75\,s & 0 \\
 & Fable 5.2$^\dagger$ & all 30 used & 352 & 25 of 30 & 79 & 13 & 10 & 14.9\,s & 0 \\
\bottomrule
\end{tabular}

%% file: generated/arm3-runs.tex
\begin{tabular}{@{}llrrrrrrr@{}}
\toprule
Setup & Policy & Decisions & Training rides finished & Last 5{,}000 & Hours & Inside & Beyond & Plain ride \\
\midrule
Bolted e-bike & seed 1 & 12M & 63{,}114 of 100{,}254 & 99.7\% & 3.0 & 14 & 10 & 7.65\,s \\
 & seed 2 & 12M & 61{,}296 of 99{,}918 & 99.8\% & 3.1 & 14 & 11 & 7.6\,s \\
 & seed 3 & 12M & 59{,}342 of 99{,}149 & 99.7\% & 3.8 & 14 & 8 & 7.6\,s \\
\addlinespace
Free e-bike & seed 1 & 50M & 1 of 199{,}475 & 0.0\% & 17.3 & 0 & 0 & -- \\
 & seed 2 & 50M & 185{,}278 of 361{,}779 & 78.9\% & 18.5 & 12 & 5 & 7.6\,s \\
 & seed 3 & 50M & 1 of 218{,}731 & 0.0\% & 17.8 & 0 & 0 & -- \\
\addlinespace
Free pedaling & seed 1 & 100M & 111{,}451 of 429{,}954 & 75.5\% & 39.3 & 14 & 8 & 11.9\,s \\
 & seed 2 (resumed) & 100M & 39{,}939 of 420{,}001 & 52.5\% & 38.5 & 13 & 2 & 23.5\,s \\
 & seed 1, hinted & 100M & 269{,}694 of 535{,}434 & 83.2\% & 33.4 & 14 & 11 & 9.65\,s \\
\bottomrule
\end{tabular}